\documentclass[conference]{IEEEtran} %
\usepackage{times}
\usepackage{xcolor}
\usepackage[numbers,sort]{natbib}

\usepackage{amsmath}
\usepackage{graphicx}
\usepackage{tikz}%

\usepackage[bookmarks=true]{hyperref}
\hypersetup{
  pdftitle={DUO: Doubling Dexterity with Double the DoFs},
  pdfauthor={Hunter Tsai, Rishabh Garg, Henry Tsai, Zizhuo Wang, Raj Saravanan, Zi Wang, Evan Grover, Neha Dinesh, Jingxiang Mo, S. Shankar Sastry, and Haoru Xue},
}

\DeclareRobustCommand{\sysname}{\texorpdfstring{\textsc{Duo}}{DUO}}

\title{\sysname: Doubling Dexterity with Double the DoFs}

\newcommand{\aff}[1]{\textsuperscript{#1}}
\author{\authorblockN{Hunter Tsai\aff{*,1,2}, Rishabh Garg\aff{*,2}, Henry Tsai\aff{*,1}, Zizhuo Wang\aff{1}, Raj Saravanan\aff{1}, Zi Wang\aff{1},\\
Evan Grover\aff{2}, Neha Dinesh\aff{1}, Jingxiang Mo\aff{2}, S. Shankar Sastry\aff{1} and Haoru Xue\aff{1}}
\authorblockA{\aff{1}University of California, Berkeley, \aff{2}Gradient Robotics\\
\aff{*}Equal contribution\\
Email: hunter.tsai@berkeley.edu}}

\makeatletter
\let\DUOtitleblock\@maketitle
\newif\if@DUOteaserdone
\newcommand{\@DUOteasercaption}{\textbf{\sysname{}} adds shearing and fingertip force sensing to the parallel-jaw grasp, enabling in-hand reorientation with two fingers.
(1--4)~Sliding the fingertips past each other threads a nut in place, without moving the wrist.
Fingertip load cells record grip force, which is folded into the virtual targets the policy learns.
(A--F)~The same motion supports fine adjustments across varied objects.}
\def\@maketitle{\DUOtitleblock
  \begin{minipage}{\textwidth}\centering
    \includegraphics[width=\textwidth]{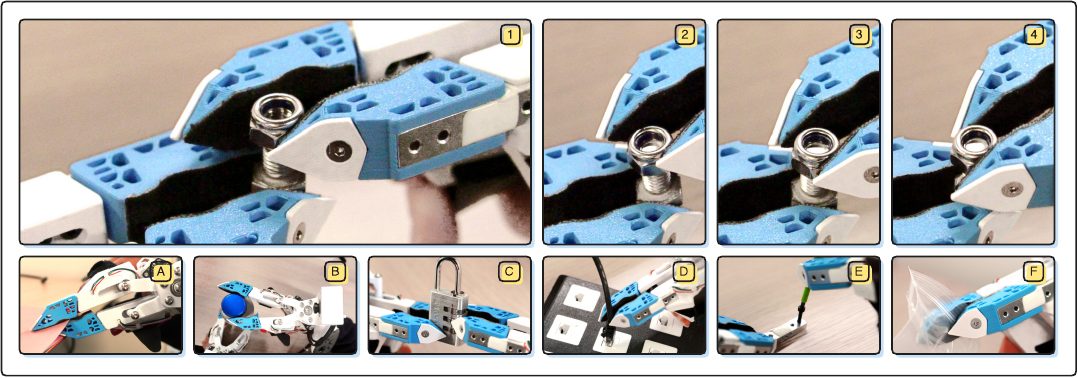}%
    \setcounter{figure}{0}%
    \def\@captype{figure}%
    \if@DUOteaserdone
      \begin{NoHyper}\caption{\@DUOteasercaption}\end{NoHyper}%
    \else
      \caption{\@DUOteasercaption}%
      \label{fig:teaser}%
      \global\@DUOteaserdonetrue
    \fi
  \end{minipage}}
\makeatother

\begin{document}
\maketitle

\begin{abstract}
The Universal Manipulation Interface (UMI) enabled scalable data collection using the same end effector for humans and robots.
However, most UMI-style grippers only have one degree of freedom (DoF) to control grip width.
This makes some dexterous tasks awkward or infeasible due to the lack of in-hand reorientation.
Multi-fingered hands improve dexterity at the cost of requiring motion retargeting and increasing mechanical complexity.
Scalable dexterity requires balancing these two design paradigms for end effectors.
We present \sysname{}, which combines grip width and \textit{shearing}: a second DoF that allows a person to rub their thumb and index fingertips in parallel.
This enables in-hand reorientation using only two actuators per end effector.
\sysname{} records trigger-synced video, finger angles, and contact forces for training force-aware manipulation policies.
Grip force is encoded as virtual target positions to squeeze an object tighter.
We will test two hypotheses: adding a second DoF increases task efficiency over a 1-DoF gripper, and predicting a single virtual target improves grasp stability compared to predicting grip force and position separately.
Website: {\hypersetup{hidelinks}\href{https://duo-gripper.github.io}{\textcolor[HTML]{5BA4DC}{\textbf{duo-gripper.github.io}}}}

\end{abstract}

\IEEEpeerreviewmaketitle

\section{Introduction}\label{sec:intro}
Embodied intelligence requires vast amounts of human interaction data to learn from.
However, this data remains expensive to collect, and collecting it at scale today requires tradeoffs in granularity and diversity.
The UMI family of handheld interfaces~\cite{UMI} offers a scalable approach by decoupling human demonstrations from physical teleoperation.
Their portability and affordability enable diverse in-the-wild data collection for dexterous manipulation.

Despite their scalability, existing interfaces face two challenges.
The first is limited task coverage.
Conventional grippers~\cite{UMI,Choi2026UMIFT} have limited degrees of freedom (DoF), restricting the interactions they can capture, particularly in-hand reorientation.
Multi-fingered designs~\cite{DexCap,DexUMI,DexPort} recover this dexterity, but at higher cost and complexity.
The second is data quality.
UMI estimates gripper width visually from fiducial markers~\cite{UMI}, which can fail under motion blur and occlusion.
As interfaces add sensors such as force~\cite{Choi2026UMIFT}, their streams must also be synchronized, and residual timing offsets misalign observations with actions.
Our goal is to expand the range of demonstrable skills while keeping the affordability and reliability needed for high-quality, scalable robot learning.

Our approach, \sysname{}, addresses task coverage by adding a single motion to the parallel-jaw grasp: shearing.
Much of in-hand dexterity comes from two fingertips sliding past each other, as when rolling a key between the thumb and index finger.
\sysname{}'s two fingers each rotate on their own axis, so they can grip together or shear in opposite directions.
Where a \mbox{1-DoF} gripper must regrasp or rely on wrist motion to reorient an object, \sysname{} can roll and slide it in place, which helps with finer tasks such as threading a small~nut~(Fig.~\ref{fig:teaser},~\mbox{1--4}).

To address data quality, \sysname{} replaces visual estimation with sensor measurement.
Magnetic encoders and fingertip load cells measure finger angle and grip force, and a hardware trigger syncs both with every camera frame.
The trigger is driven by a clock shared across both grippers.
This avoids marker dropouts and reduces timing offsets between gripper sensors that can induce causal confusion~\cite{deHaan2019Causal}.
Gripper poses, tracked by a VR headset, are outside the trigger; we retime the gripper streams onto the headset's clock (Sec.~\ref{sec:data-collection}).
A geared centering linkage keeps the camera between the fingers during shearing, so the view stays on the grasp.
Unlike glove-based interfaces~\cite{DexCap}, \sysname{} keeps the two-finger form of UMI and needs no retargeting, and its 3D-printed and off-the-shelf parts bring a pair of grippers in under \$700.

We examine two hypotheses using \sysname{}:
\textbf{Hypothesis 1 (H1):} A 2-DoF gripper completes manipulation tasks more efficiently than a 1-DoF gripper: with higher success, shorter execution time, and fewer regrasps.
\textbf{Hypothesis 2 (H2):} Predicting one virtual target for the gripper, rather than separate grip force and position, improves grasp stability.
The same finger angle can come with very different grip forces, so angle alone is a poor grasp action.
UMI-FT~\cite{Choi2026UMIFT} has its policy predict a gripper width and a grasp force, which a grasp controller tracks together.
The two must agree, and an error in either can change the grip.
We instead shift each recorded angle to the target at which the gripper's PD law would produce the force the load cell measured (Sec.~\ref{sec:policy}).
On contact the PD law reproduces that force, and without contact the finger stops at the target, much as PD targets outperform torques as actions in learned locomotion~\cite{Peng2017ActionSpace}.
The target combines angle and force, so both must be sampled at the same instant, which hardware-triggered synchronization provides.

\section{Method}\label{sec:method}
Extensions to the original UMI range from a simple parallel-jaw gripper to a sensorized hand exoskeleton~\cite{DexUMI}.
This prompts two questions:
\begin{enumerate}
  \item \textit{Which hand capabilities matter most\\for dexterous manipulation?}
  \item \textit{What data collector design best balances those capabilities with engineering constraints for maximizing the diversity and quantity of in-the-wild data?}
\end{enumerate}

\sysname{} adds in-hand reorientation to a two-finger handheld gripper.
In-hand reorientation allows humans to reposition a grasped object without regrasping, such as spinning a nut onto a bolt or turning a bottle cap.

\begin{figure}[b]%
  \centering
  \begin{tikzpicture}
    \definecolor{figink}{HTML}{1F1F1F}
    \node[draw=figink, line width=0.8pt, rounded corners=2.16pt, inner sep=0pt]
      {\includegraphics[width=\dimexpr\columnwidth-0.8pt\relax, trim=0 0 0 13pt, clip]{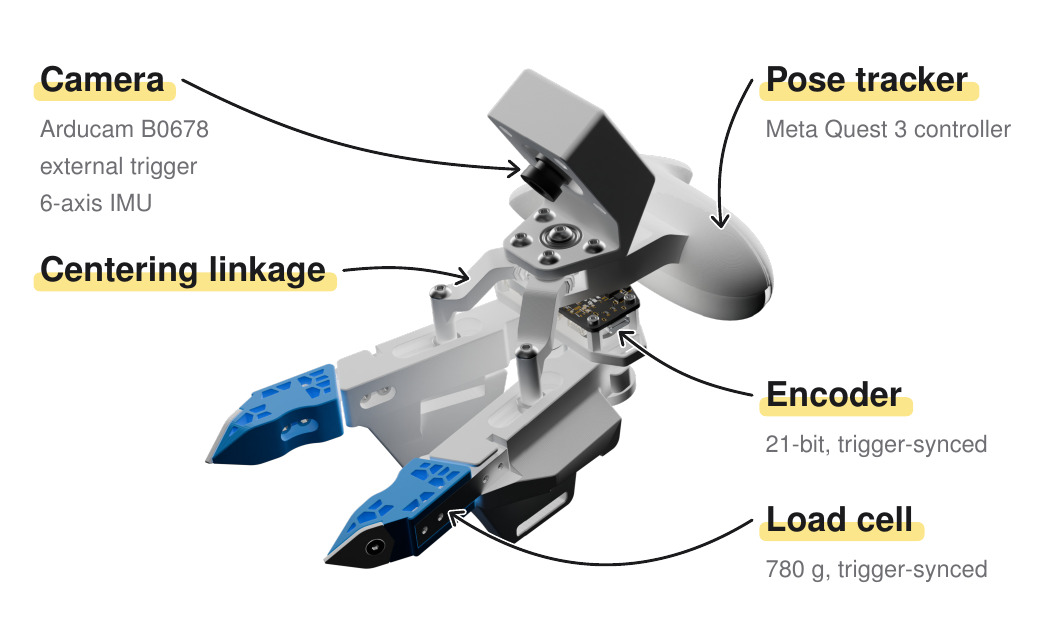}};
  \end{tikzpicture}%
  \caption{\textbf{The \sysname{} data collection gripper.} The camera and pose tracker sit on a mount that the centering linkage keeps between the two fingers.
  Each finger has an encoder for its angle and a load cell for grip force.}
  \label{fig:gripper-callouts}
\end{figure}

\begin{figure*}[t]
  \centering
  \includegraphics[width=0.99\textwidth]{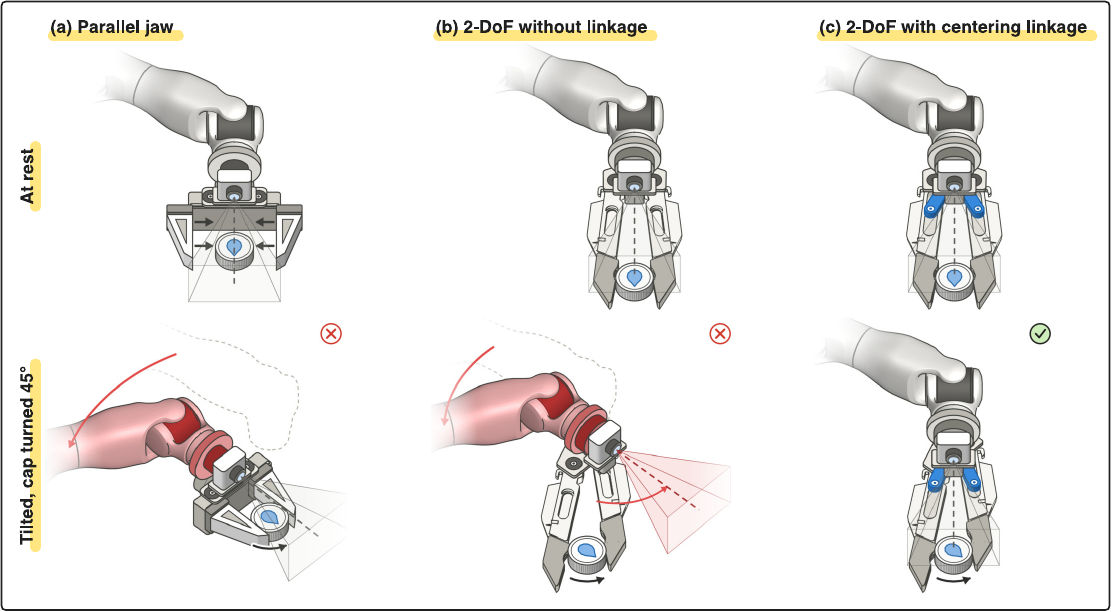}%
  \caption{\textbf{Centering linkage.} It keeps the wrist camera aimed between the fingers while they shear.
  Top: all three designs at rest.
  Bottom: cap turned 45\textdegree.
  (a)~A parallel jaw cannot shear, so the whole wrist must rotate.
  (b)~Without the linkage, the camera swings with one finger and its view (red cone) leaves the cap.
  (c)~With the centering linkage (blue linkage arms), the camera stays centered on the cap.}
  \label{fig:centering-linkage}
\end{figure*}

\subsection{Shear Manipulation}
Handheld 1-DoF data collection grippers are either trigger-based or worn on the fingers as a parallel-jaw or rotary gripper.
A trigger records when the operator squeezes but not how hard the fingers press, and pulling it is less natural than closing the fingers directly.
A worn parallel jaw follows the fingers but allows only one motion, so operators may twist their wrist to help close it, which can teach the robot to move its arm to close the gripper.
Parallel-jaw and rotary 1-DoF grippers offer little in-hand reorientation.

Dexterous end effectors, from three-finger grippers to humanoid hands, reorient objects by twisting and shearing them within the grasp, but each added DoF adds weight, cost and complexity.
We therefore limit \sysname{} to two DoF and ask which second DoF adds the most.
Shearing slides two fingertips in opposite directions with the object between them, as the thumb and index finger do when rolling a pencil.
It needs only one DoF beyond the parallel jaw, yet it produces rolling and sliding motions that a 1-DoF gripper cannot readily produce~\cite{Spiers2018VariableFriction}.
\sysname{} therefore adds thumb--index shearing as its second DoF.

\subsection{Mechanical Design}
\sysname{} is a two-finger gripper that can be worn by a human to collect data or mounted on a robot to manipulate objects.
It consists of a single \textit{core}, a \textit{camera mount assembly}, two \textit{fingers}, and two \textit{linkage arms} (Fig.~\ref{fig:gripper-callouts}).
\sysname{} is constructed using 3D-printed PLA parts for structure and metal ball bearings with standoffs for rotational movement.
This keeps its cost low and its parts easy to replace.

The core consists of encoders, a printed circuit board (PCB) for transmitting data, and two shafts about which the fingers can rotate.
As the fingers move between open, closed, and shear positions, these components act as a middle link that can rotate in yaw about the camera mount assembly.
The camera mount assembly consists of an Arducam 2\,MP color global-shutter camera with a 186\textdegree{}@5.2\,mm IR-corrected fisheye M12 lens and a Meta Quest 3 controller, whose 6-DoF pose is tracked by a Meta Quest 3S headset.
The core enables shear motion of the end effector while simultaneously allowing the camera to stay in a fixed location relative to the wrist mount, regardless of gripper finger position.
It stays at 0\textdegree{} of yaw when the fingers are parallel.

In the data collection gripper, the core is unpowered and follows the hand motions of a human operator during data collection.
The actuated gripper used for deployed manipulation contains two 12\,V Feetech STS3250 servos and uses a robot-arm mount in its camera assembly in place of the Meta Quest controller.

\subsection{Fingers}
Each finger consists of a base, a load cell for sensing, a fingertip, and a fingernail.
The base of the finger contains a guide slot on the top for the linkage arm and adjustable bands to secure the wearer's fingers to the gripper during data collection.
\looseness=-1 %

Grip force matters because the same finger opening can correspond to very different forces, depending on the object's stiffness.
Rather than a costly force-torque or tactile sensor, each finger uses an off-the-shelf single-axis load cell (Phidgets 3132, 0--780\,g) between the base and fingertip, which measures normal grip force for about \$12 per finger.
Each load cell is calibrated against known weights, reading within $\pm$1\,g on a held-out check weight.
A thin printed fingernail on each tip lets the finger slide under flat or thin objects, such as paper or the edge of a bag.

\subsection{Centering Linkage}
When the fingers shear, a camera fixed to either finger would swing with it and lose sight of the grasp, giving the policy an inconsistent view.
The two linkage arms have herringbone gears that mesh symmetrically and are constrained axially by the camera assembly.
The linkage arms themselves are constrained by vertical slots in the base.
They work to limit the range of motion of the fingers and maintain symmetric opening and closing.
This actively maintains the camera at the angle that bisects the two fingers, even when they are shearing (Fig.~\ref{fig:centering-linkage}).
\looseness=-1 %

\begin{figure}[!t]%
  \centering
  \includegraphics[width=\columnwidth]{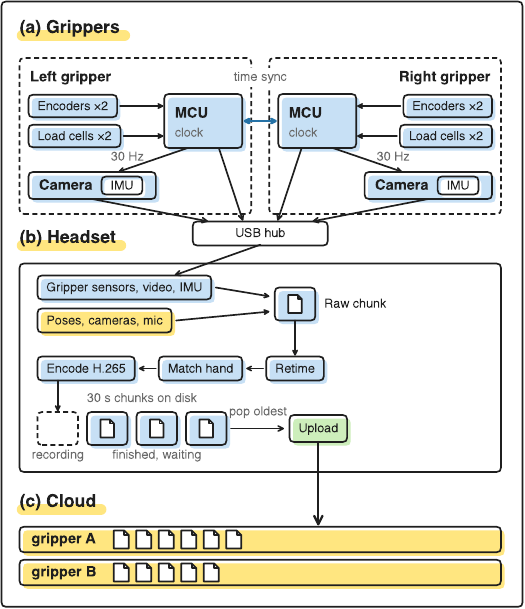}%
  \caption{Data collection pipeline.
  (a)~Each gripper's MCU samples its encoders and load cells and triggers its camera from a shared clock.
  (b)~The headset retimes, matches and encodes the streams live, writing 30\,s chunks.
  (c)~Finished chunks are uploaded to the cloud.}
  \label{fig:data-flow}
\end{figure}

\subsection{Data Collection}\label{sec:data-collection}
Each gripper has a pair of magnetic encoders, a pair of load cells, and a camera with a built-in IMU (Fig.~\ref{fig:data-flow}a).
A diametric magnet on each finger shaft sits over an MT6835 encoder on the core PCB, measuring each finger's absolute angle.
Unlike fiducial markers, the encoders need no line of sight, so finger angles stay accurate when the fingers are occluded or the lighting is poor.
A microcontroller (MCU) uses a hardware timer to sample the encoders and load cells at 120\,Hz and trigger the camera at 30\,Hz, so every fourth sample lines up with an exposure.
The two MCUs elect a leader and share a clock over a wire.
The follower stays within a few ticks of the leader, measured on its own 170\,MHz clock.
Each gripper has a pair of USB cables going into a Meta Quest~3S headset through a single hub, one for camera video and IMU and one for encoder and load cell data.
The headset records this alongside its own head and controller poses (Fig.~\ref{fig:data-flow}b).
USB can delay a message but never deliver it early, so we use the earliest arrivals to retime gripper data onto the headset's clock.
We pair each gripper with its controller by correlating the camera's gyro with the controller's rotation, which also tells us left from right.
The headset encodes the video and uploads each 30\,s chunk as it closes (Fig.~\ref{fig:data-flow}c), so a crash loses at most one chunk.
This lets us collect in the wild without manual labeling and with little risk of losing data.

\subsection{Policy Learning and Robot Control}\label{sec:policy}

We train a visuomotor policy on human demonstrations collected with \sysname{}.
Given bilateral wrist RGB images and gripper states (pose, opening, and shear), the policy predicts a sequence of relative end-effector poses, virtual targets for opening, and shear angles.

We fold the measured grip force into the opening action before training (H2).
The robot gripper's motor applies the PD law $\tau = K_p(\tilde{q} - q) - K_d\dot{q}$, where $q$ is the opening angle, $\tilde{q}$ its target, and $K_p$, $K_d$ the motor gains.
At rest in contact, this torque balances the load cell's normal force $f$ at moment arm $r$, so we label each sample with the virtual target $\tilde{q}_t = q_t - r f_t / K_p$.
DexForce~\cite{Chen2025DexForce} derives similar force-informed targets from kinesthetic demonstrations with a dexterous hand.
ACP~\cite{Hou2024ACP} uses virtual targets for the robot arm's pose.

The predicted actions are executed through a low-level controller that coordinates arm motion and gripper actuation.
An inverse kinematics controller tracks the predicted end-effector poses by computing the corresponding robot joint targets.
In parallel, the gripper's PD controller tracks the predicted virtual targets and shear angles.
The policy replans periodically while the low-level controller tracks the commanded actions.

\section{Experiments and Hypotheses}\label{sec:experiments}
\subsection{Experimental Overview}
We plan one experiment per hypothesis.
For H1, we will test whether the shear DoF lets a policy complete tasks more efficiently than a 1-DoF gripper.
For H2, we will test whether predicting one virtual target for the gripper, rather than separate grip force and position, improves grasp stability.
We will run experiments in simulation, with policies trained on simulated demonstrations, and on hardware, with policies trained on human demonstrations.

\subsection{Improving Manipulation Efficiency (H1)}
Many manipulation tasks can be done with a 1-DoF gripper, but only by moving the wrist or regrasping to rotate the object.
Shear rotates the object within the grasp through a single gripper action, which we expect to shorten execution and reduce regrasps.
To isolate the shear DoF, we will compare \sysname{} against itself in a 1-DoF configuration \mbox{with shear disabled}.

We will measure this across a set of rotational manipulation and alignment-sensitive insertion tasks, including bottle opening, light bulb installation, Ethernet connector insertion, padlock key insertion, and centrifuge tube capping.
While rotational tasks exploit angular displacement within the grasp, insertion tasks benefit from fine orientation corrections without repositioning the wrist.
Additional demonstrations involving object sorting, cryovial sealing, and biomedical sample handling illustrate the broader range of tasks supported by the interface.
For each task, we will compare the two configurations on task success, execution time, and regrasp count.

\begin{figure*}[t]
  \centering
  \includegraphics[width=\textwidth]{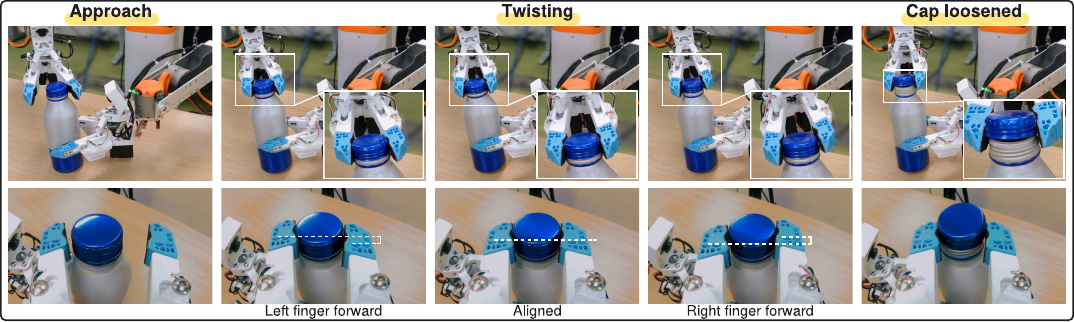}%
  \caption{Robot bottle-cap twisting.
  Third-person (top) and right-wrist (bottom) views show the fingers shearing to loosen the cap.
  Insets show the finger positions during twisting and the exposed bottle-neck threads.
  Dashed guides compare finger-pad heights in the wrist view.}
  \label{fig:real-robot-twisting}
\end{figure*}

We train a diffusion policy on human demonstrations collected with \sysname{} and deploy it on the robot for bottle-cap twisting.
As shown in Fig.~\ref{fig:real-robot-twisting}, the paired third-person and right-wrist views capture the fingers grasping and rotating the cap through relative tangential motion.

\subsection{Virtual Targets vs.\ Separate Force and Position (H2)}
During contact-rich manipulation, the gripper state does not necessarily reflect the actuation intended by the demonstrator.
For example, the demonstrator may continue exerting considerable grasping effort even as finger motion ceases.
We sense this otherwise unobserved effort via fingertip force measurements and fold it into virtual targets (Sec.~\ref{sec:policy}).
To test H2, we will compare policies trained on these targets with policies that predict grip force and position separately, as in UMI-FT~\cite{Choi2026UMIFT}, on grasp success, force error, and closure after contact loss.
These targets combine finger angle and force, so both must be measured at the same instant: an offset of a few milliseconds can pair a grasp force with a finger angle from before contact, confounding the causal relationship between articulation and its mechanical consequences~\cite{deHaan2019Causal}.
\sysname{} samples both on the same tick, whereas UMI-FT~\cite{Choi2026UMIFT} infers finger width from camera markers and must align it with force after collection.

\begin{figure}[t]
  \centering
  \includegraphics[width=\linewidth]{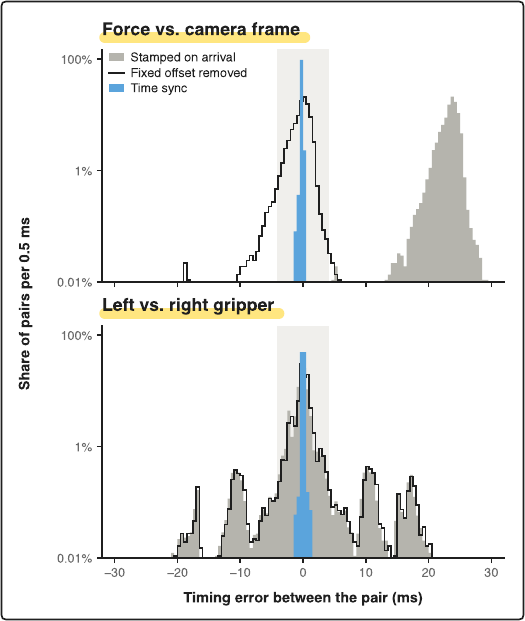}%
  \caption{Timing error between paired streams (0.5\,ms bins, log scale): force vs.\ camera frame (top) and left vs.\ right gripper (bottom).
  Shaded: $\pm$4.17\,ms, half a sample period; pairs outside it match the wrong sample.}
  \label{fig:timing-error}
\end{figure}

The sensing architecture of \sysname{} improves upon that of UMI-FT~\cite{Choi2026UMIFT} via direct kinematic measurement and hardware-level synchronization of gripper sensing.
Rather than inferring finger articulation from visual markers, \sysname{} uses encoders, avoiding uncertainties associated with occlusion, motion blur, and limited camera sampling rates.
Encoder and force measurements are acquired at 120\,Hz on a shared hardware clock, which also triggers camera exposures at 30\,Hz.
This is particularly important at the immediate moment of contact, since retrospective synchronization cannot recover unobserved finger motion between camera frames.
Precise force--encoder alignment lets the targets capture grasp formation as it happens.
\looseness=-1 %

As an ablation, we will also train identical policies on demonstrations collected with and without hardware-level synchronization.
During physical deployment, we will compare grasp success rates and examine whether temporal misalignment leads to premature grasp closure, insufficient grasp force, or delayed corrective actions.

Fig.~\ref{fig:timing-error} shows the benefit of time sync.
Stamped on arrival, force lags the camera frame by about 24\,ms, and samples from the two grippers are spread over $\pm$20\,ms.
Removing a fixed offset centers force against the camera, but leaves the jitter.
Between grippers there is no offset to remove, and pairs still land one or two samples apart.
This problem grows with the number of streams~\cite{UMI}.
Prior systems align streams after collection using a feature they share, such as audio~\cite{Shrestha2007Audio}, visual markers~\cite{Liu2025ViTaMIn}, or motion~\cite{Xu2025exUMI}, or infer capture time from arrival time~\cite{Olson2010Passive}.
Temporal calibration estimates a constant offset~\cite{Furgale2013Unified,Qin2018Online,DexUMI} and does not address jitter.
With time sync, we estimate that most pairs fall within 0.5\,ms, with tails to 1.5\,ms.
This limit is set by USB delivery timing, not our sync: the grippers stay within a few ticks of each other, but the headset only sees when data arrives over USB.
Misalignment hurts policies in practice: aligning modalities raised task success from 0.5/0.3/0.2 to 0.9/0.8/0.7 in \mbox{ViTaMIn-B}~\cite{Li2025ViTaMInB}.
\looseness=-1 %

\section{Related Work}\label{sec:related}
The Universal Manipulation Interface (UMI)~\cite{UMI} is a portable data collection framework built around a handheld parallel-jaw gripper, recording wrist-centric visual observations, 6D pose trajectories, and gripper aperture during human demonstrations.
By imitating the morphology and sensory perspective of the robot end effector, UMI circumvents the infrastructure demands of robot teleoperation and reduces the embodiment mismatch inherent in learning dexterous manipulation from human videos.
Subsequent adaptations have enriched UMI with contact acoustics~\cite{ManiWAV}, fine-grained visuotactile sensing~\cite{TouchInTheWild}, and direct fingertip force/torque measurements~\cite{Choi2026UMIFT}, while others extend data collection to mobile and whole-body manipulation~\cite{Hommi,umilegs}.

\section*{Acknowledgments}
We thank the engineering team at Gradient Robotics for providing fabrication equipment, hardware support, and software guidance.
We thank PrismaX for collecting demonstrations with \sysname{} across a wide variety of tasks.
We also thank the UC Berkeley EECS 106A students who helped \mbox{with data collection}.

\newpage %
\bibliographystyle{plainnat}
\bibliography{references}

\typeout{get arXiv to do 4 passes: Label(s) may have changed. Rerun}
\end{document}